\documentclass[10pt,twocolumn,letterpaper]{article}
\usepackage[pagenumbers]{cvpr}

\usepackage{siunitx}
\usepackage{enumitem}
\usepackage{algorithm}
\usepackage{algpseudocode}
\usepackage{graphicx}
\usepackage{xcolor}
\usepackage{colortbl}

\newcommand{\method}{\textnormal{\textsc{TrimData}}\xspace}

\definecolor{cvprblue}{rgb}{0.21,0.49,0.74}
\usepackage[breaklinks,colorlinks,allcolors=cvprblue]{hyperref}

\def\confName{CVPR}
\def\confYear{2027}

\title{TrimData: Transfer-Aware Multimodal Data Selection}
\author{Luyang Zhang\\
Carnegie Mellon University\\
{\tt\small luyangz@andrew.cmu.edu}
\and
Jialu Wang\\
University of California, Santa Cruz\\
{\tt\small faldict@ucsc.edu}
}

\begin{document}
\pagestyle{plain}
\raggedbottom
\maketitle

\begin{abstract}
Vision-language models learn from a large pool of image-text pairs drawn from several datasets.
 By keeping examples that help the model learn, data selection aims for the largest performance gain at a fixed training cost or comparable performance with less computation.
 The two decisions are how much data to take from each dataset and which examples to keep.
 The benefit of adding a dataset depends on what the model can already learn from the training data.
 The challenge is to choose dataset proportions based on how the mixture affects learning, while choosing individual examples based on how much their images help predict the answer. We introduce \method, which uses different measurements for the two decisions. It first runs short training experiments, varying how much of the training set comes from each dataset to estimate the effect on loss for examples held out from training. These estimates guide how much data to take from each dataset, aiming to lower predicted loss on the target dataset while limiting any predicted increase on each of the other training datasets. To choose training examples, \method measures how the loss on the reference answer changes when the image's visual content is removed. Our method removes the examples for which the image helps least, then samples from those that remain to fill each dataset's count.
 We evaluate \method at selection budgets from 5\% to 20\% with LLaVA-1.5-7B and LLaVA-1.5-13B. Our method outperforms published baselines at multiple budgets and with both model sizes. At the 10\% budget with the 7B model, \method outperforms random selection on all eleven benchmarks, with relative gains from 1.91\% to 19.86\%, and beats all tested data selection baselines on seven of the eleven, with relative gains from 0.38\% to 11.63\%.
\end{abstract}

\section{Introduction}
\begin{figure*}[t]
\centering\includegraphics[width=\textwidth]{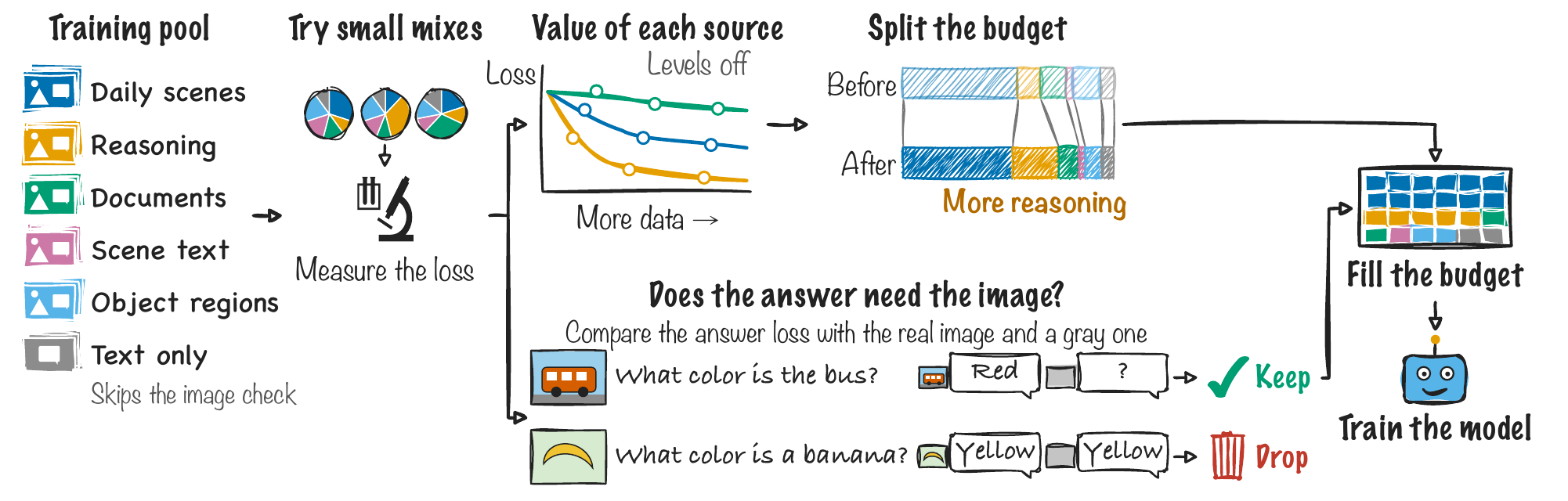}
\caption{\textbf{Two decisions under a fixed data budget.} Short training runs guide how many examples to take from each dataset. \method compares the loss on the reference answer with and without image content. Within each dataset, our method compares examples with answers of similar length, removes those for which the image helps least, and samples from those that remain to fill the dataset's count.}
\label{fig:overview}
\end{figure*}

Vision-language models learn from datasets that emphasize different skills. For tasks such as question answering and dialogue, these models can train on a pool of training examples, many paired with an image~\cite{liu2023visual,liu2024improved}. The pool is assembled from several datasets that teach skills such as recognizing objects, reading text, spatial reasoning, and extended dialogue. Data selection matters for both effectiveness and efficiency. Choosing examples that teach useful skills instead of repeating what other examples already teach can improve model performance at a fixed training budget. A well-chosen subset of training data can also reduce the computation needed to reach comparable performance.
 The two decisions are how much data to take from each dataset and which examples to keep.

The same budget can yield very different dataset proportions. At a budget of about 10\% of the same pool, the two reading datasets, OCR-VQA and TextVQA, account for 11.4\% of the examples selected by a COINCIDE adaptation~\cite{lee2024concept} and 21.3\% of those selected by DataTailor~\cite{yu2025mastering}, compared with 15.4\% of the full pool. Short training runs can estimate how changing dataset proportions affects the model~\cite{liu2025regmix,ye2025data,li2025mixing}, but a dataset's average loss does not say which examples to keep. For that second decision, prior methods score examples by quality, diversity, expected benefit to training, or how much the image helps predict the answer~\cite{chen2024your,lee2024concept,yu2025mastering,xia2024less,dong2026visnec}. Ranking all examples together, however, also lets those scores determine the dataset proportions. A dataset with shorter answers or a different question format might receive a larger share even if taking more from that dataset would not improve the model.

To address these limitations, we start from the idea that the two decisions call for different kinds of evidence. A dataset may add little when other datasets already teach the same skill, so its value depends on the mixture. Even questions about the same image can demand different visual details. Recognizing a bicycle may require its overall shape, while deciding whether it is in front of or behind a car requires reading the positions of both objects.
 Mixture experiments show how dataset proportions affect answer loss. Image comparisons reveal which individual answers benefit from the image.

\method follows these two steps (\cref{fig:overview}). First, our method runs short training experiments on small mixtures with different dataset proportions and measures answer loss on held-out examples from each dataset.
 A simple function fitted to these runs predicts each dataset's loss for different proportions. \method chooses the proportions predicted to lower loss on a chosen dataset the most, while limiting each other dataset's predicted loss increase relative to a reference random selection. Second, a pilot trained on roughly equal numbers of examples from each dataset computes the loss of the first recorded answer in each candidate example twice: once with its image, and once with the image replaced by a flat gray one. The examples for which the real image helps least are removed. We compare examples within each dataset and among answers of similar length, rather than applying one cutoff to the whole pool. Finally, \method samples at random from the remaining examples until each dataset reaches its number from the first step.

We evaluate \method at selection budgets from 5\% to 20\% with LLaVA-1.5-7B and LLaVA-1.5-13B. At the 10\% budget with the 7B model, our method outperforms random selection on all eleven benchmarks, with relative gains from 1.91\% to 19.86\%, and beats all tested data selection baselines on seven of the eleven, with relative gains from 0.38\% to 11.63\%. With the training recipe fixed at this budget, using both selection steps gives a higher four-benchmark average than using either alone. At 5\%, \method averages 64.28\% across four benchmarks with the 7B model, ahead of COINCIDE and DataTailor. Reusing the 20\% set selected with the 7B model to train the 13B model gives 68.86\% across the same benchmarks, compared with 68.49\% for COINCIDE and 68.45\% for DataTailor.

{\widowpenalty=10000
Our contribution is a data-selection method that gives separate roles to evidence about the training mixture and evidence about individual examples. \method uses short training runs to choose dataset proportions and image comparisons to filter the examples within each dataset. Keeping these decisions separate prevents differences in example scores from silently determining how the data budget is divided. We also provide comparisons that isolate the two decisions and distinguish the effect of filtering from that of restricting the available examples. These comparisons support using both measurements to construct a training set under a fixed data budget.\par}

\section{Related Work}
\textbf{Scoring and selecting examples.}
Some selectors rank examples across datasets, so the amount taken from each dataset follows from the ranking. Self-Filter prefers difficult instructions and penalizes similar examples~\cite{chen2024your}. LESS uses gradients to estimate how much each training example helps a target task~\cite{xia2024less}, and ICONS extends it to many tasks by keeping the examples that most tasks rank highly~\cite{wu2024icons}. Data valuation that quantifies each example's contribution to training can also be used to price training data~\cite{zhang2025fairshare} and to compensate creators whose work trains generative models~\cite{zhang2026credit}. Others first give each task or cluster a share of the budget, then select within it. TIVE sets task shares from the average influence of each task's examples~\cite{liu2024less}. COINCIDE clusters examples by the concepts and skills they involve, and gives each cluster a share based on how much it helps the other clusters and how dense it is~\cite{lee2024concept}. DataTailor scores examples for informativeness, uniqueness and representativeness, and sets each task's share from its estimated difficulty~\cite{yu2025mastering}. \method uses losses measured in short training runs to set dataset proportions rather than deriving those proportions from example or group scores.

\textbf{Choosing dataset proportions.}
A second line of work predicts how dataset proportions affect performance. RegMix trains small models on many mixtures and fits a regression from the proportions to performance~\cite{liu2025regmix}. Data Mixing Laws predicts validation loss from the proportions with a fitted formula~\cite{ye2025data}, and Data Mixing Optimization fits loss curves on small training mixtures to choose proportions for fine-tuning~\cite{li2025mixing}. DataProphet predicts which training datasets will help a target benchmark without training a model for each candidate~\cite{qi2026demystifying}. Datamodels predict a model's outputs from the subset of data it was trained on~\cite{ilyas2022datamodels,engstrom2024dsdm}. Mixture-then-Select first decides how many examples to take from each domain, then ranks the examples within each domain by attribution score~\cite{zhang2026pick}. \method uses the estimated proportions to set a count for each dataset, then fills each count from examples that pass an image-based filter.

\textbf{Measuring image dependence.}
Models can answer some image questions from patterns in the text alone~\cite{goyal2017making,agrawal2018dont}. VisNec measures \emph{visual necessity} by comparing the loss on the same answer before and after masking image tokens. It keeps the highest-scoring examples within groups of similar questions~\cite{dong2026visnec}. \method instead replaces the image with a uniform gray image and applies its filter within each dataset among answers of similar length.

\section{Method}
\label{sec:method}
\method first uses short training runs to choose how many examples to take from each dataset (\cref{sec:allocation}). Our method then filters examples within each dataset according to how much the image helps predict the answer (\cref{sec:visual}). Finally, \method samples from the remaining examples to fill each dataset's count (\cref{sec:construction}).

\subsection{Choosing how much data to take}
\label{sec:allocation}
The training pool $\mathcal D=\bigcup_{g=1}^{G}\mathcal D_g$ contains $G$ datasets, called \emph{sources} (e.g., COCO, GQA, OCR-VQA, TextVQA, Visual Genome, and a text-only dataset). Each training example is selected as a whole, including every question-and-answer turn and any accompanying image. Given a starting model $\theta_0$ (the model before instruction tuning) and a budget of $K$ examples, \method returns a training set $S\subseteq\mathcal D$ of exactly $K$ examples.

\textbf{Pilot runs.}
A \emph{pilot} is a short training run that starts from $\theta_0$. All pilots train on the same number of examples with the same schedule. They differ only in the source proportions $w$, where $w_g$ is the fraction of training examples from source $g$. After training, we measure each pilot's answer loss on held-out examples from every source, none of which the pilot saw during training. Answer loss is the average cross-entropy over the answer tokens. A lower loss means the model assigns higher probability to the recorded answer. Comparing pilots then shows how changing the proportions changes the loss on each source.

\textbf{Predicting loss from data proportions.}
For each source $t$, we fit a function that predicts its held-out answer loss from the training proportions $w$:
\begin{equation}
\widehat L_t(w)=c_t-d_t\log z_t(w),\quad
z_t(w)=\epsilon_t+\sum_{g=1}^{G}T_{tg}w_g,
\label{eq:response}
\end{equation}
where $d_t>0$, $\epsilon_t>0$, and $T_{tg}\geq0$. The index $g$ runs over the sources used for training, and $t$ is the source whose loss is predicted. The quantity $z_t(w)$ can be read as an effective amount of training data for source $t$, in which data from source $g$ is counted with weight $T_{tg}$. We fix $T_{tt}=1$, so each source's own data has weight one and the other weights are measured relative to it. These cross-source weights make the allocation \emph{transfer-aware}: they predict how training data from one source contributes to answer prediction on another. The weights need not be symmetric: $T_{gt}$ can differ from $T_{tg}$. Because of the logarithm, the predicted loss keeps falling as $z_t$ grows, but by smaller amounts each time (diminishing returns); data-mixing work fits similar saturating loss curves~\cite{li2025mixing}. The offset $c_t$ shifts the curve up or down, $d_t$ sets how quickly the loss falls as $z_t$ grows, and $\epsilon_t$ keeps $z_t$ positive so that the logarithm is defined. We fit the parameters by least squares, minimizing the squared differences between predicted and measured pilot losses. We use the fitted function only to predict losses; we do not interpret its coefficients as causal effects.

\textbf{Constrained optimization.}
We fix a uniform random draw of $K$ examples as the reference. If this draw takes $k_g^{\rm ref}$ examples from source $g$, the reference proportion is $u_g=k_g^{\rm ref}/K$, which approximates that source's share $|\mathcal D_g|/|\mathcal D|$ of the pool. We specify a \emph{target} dataset $t_\star$ whose predicted loss should be reduced. We choose the source proportions $w$ by solving
\begin{align}
\min_w\;&\widehat L_{t_\star}(w),\nonumber\\
\text{s.t. }&\mathbf1^\top w=1,\quad
\underline\rho_g u_g\leq w_g\leq\overline\rho_g u_g,\label{eq:allocation}\\
&\widehat L_t(w)\leq(1+\tau_t)\widehat L_t(u)\quad(t\ne t_\star).\nonumber
\end{align}
The first constraint makes the proportions sum to one. The second keeps each proportion within fixed factors of its reference value, with $0<\underline\rho_g\leq1\leq\overline\rho_g$. Because every reference proportion and every lower factor is positive, every source keeps some data. The third constraint protects the other sources: $\tau_t\geq0$ is the largest allowed relative increase in the predicted loss of source $t$ compared with the reference proportions. Each of these limits must hold on its own, so a large predicted gain on the target cannot make up for exceeding the limit on another source. Once the response parameters are fitted, this continuous allocation problem is equivalent to a linear program (see the appendix). We solve it numerically, then round and check the resulting counts.

Finally, we round $Kw_g$ to whole numbers $k_g$, the \emph{quotas}, which give the number of examples taken from each source. They sum to $K$, do not exceed the number of examples available in each source, and still satisfy the constraints. The appendix gives the solver and rounding details.

\subsection{Choosing which examples to keep}
\label{sec:visual}
\textbf{The visual-necessity score.}
For training example $i$, let $q_i$, $a_i$ and $x_i$ be its first question, first answer and image. We score only this first turn; training still uses every turn of a selected example. A scoring model $\theta_p$ (defined below) gives the answer loss $\ell_{\theta_p}(a_i\mid q_i,x_i)$; the question is given as context, but its tokens do not count toward the loss. The \emph{visual-necessity} (VN) score~\cite{dong2026visnec} is the increase in this loss when the image is replaced:
\begin{equation}
v_i=\ell_{\theta_p}(a_i\mid q_i,\widetilde x)
      -\ell_{\theta_p}(a_i\mid q_i,x_i),
\label{eq:vn}
\end{equation}
where $\widetilde x$ is a flat gray image, filled with a single color close to the mean pixel value used to normalize images (see the appendix). The gray replacement removes scene content while preserving the image input and prompt format. Both images go through the same preprocessing, so the comparison changes the image content without removing the visual input pathway. A large positive $v_i$ means that the real image makes the answer much easier to predict. A value near zero means that the answer is about as predictable with the gray replacement, and a negative value means that the model predicts the answer better with the gray image.

The scoring model $\theta_p$ is a pilot trained on roughly equal numbers of examples from every source, using the same starting model and pilot training recipe. It is separate from the pilots used to fit \cref{eq:response}. Rather than scoring the entire pool, we randomly sample, for each source with images, a subset of examples to score, called the \emph{candidate pool}. It must be large enough to fill the quota after filtering. The candidate pool excludes the examples used to train the scoring model and a held-out reference set; the appendix lists the exact exclusions. Examples without an image are neither scored nor filtered.

\textbf{Filtering within source and answer-length groups.}
Scores can differ systematically between sources, which ask different kinds of questions, and between short and long answers. A single cutoff applied to the whole pool could therefore remove far more examples from some sources or answer lengths than from others. We avoid this by comparing scores only among examples from the same source with similar answer lengths. Within each source with images, we sort the candidates by the number of words in the first answer and split them into $B$ length groups of nearly equal size. Let $b(i)$ be the group of example $i$, $n_b$ the size of group $b$, and $r_i\in\{1,\ldots,n_b\}$ the rank of $v_i$ within its group, with $r_i=1$ for the lowest score; ties are broken by example ID. For a removal fraction $\alpha\in[0,1)$, example $i$ remains available for selection if $e_i=1$, where
\begin{equation}
e_i=\mathbf1\!\left\{r_i>\lfloor\alpha n_{b(i)}\rfloor\right\}.
\label{eq:conditional-eligibility}
\end{equation}
In words, each group removes its $\lfloor\alpha n_b\rfloor$ lowest-scoring examples (the removal count rounded down), so every group loses about the same fraction $\alpha$.

\subsection{Constructing the training set}
\label{sec:construction}
Let $\mathcal C_g$ be the candidate pool of source $g$ and $\mathcal A_g=\{i\in\mathcal C_g:e_i=1\}$ the candidates that pass the filter. For the text-only source, which has no images, $\mathcal A_g=\mathcal D_g$. A valid training set takes exactly $k_g$ remaining examples from each source, giving $K$ examples in total. We check that every source has enough candidates, $|\mathcal A_g|\geq k_g$, before sampling.

A \emph{selection seed} $\zeta$ fixes a random ordering $h_\zeta$ of the examples, so the same seed always gives the same training set. We shuffle each source's remaining examples in this order and take the first $k_g$:
\begin{equation}
S_\zeta=\bigcup_{g=1}^{G}\operatorname{First}_{k_g}
\!\left(\operatorname{sort}_{h_\zeta}(\mathcal A_g)\right).
\label{eq:subset}
\end{equation}
The scores therefore act only as a filter: they decide which examples are removed, but among those that remain, a higher score gives no advantage. Different selection seeds change which examples are chosen, while the quotas and the filter stay the same.

Algorithm~\ref{alg:trimdata} summarizes the full procedure.

\begin{algorithm}[t]
\caption{\method data selection}
\label{alg:trimdata}
\small
\algrenewcommand{\algorithmicrequire}{\textbf{Input:}}
\algrenewcommand{\algorithmicensure}{\textbf{Output:}}
\begin{algorithmic}[1]
\Require Pool $\mathcal D$, budget $K$ in examples, starting model $\theta_0$, reference proportions $u$, target source $t_\star$, bounds $\underline\rho,\overline\rho$, loss tolerances $\tau$, number of length groups $B$, removal fraction $\alpha$, selection seed $\zeta$
\Ensure Selected examples $S_\zeta$, with $|S_\zeta|=K$
\State Train pilots on different source proportions; measure their held-out answer losses and fit $\widehat L_t$ for each source.
\State Solve \cref{eq:allocation} for the proportions $w$; round them to quotas $k_g$ that satisfy the constraints.
\State Use the pilot trained on roughly equal source counts as the scoring model $\theta_p$; sample candidate pools $\mathcal C_g$, leaving out the excluded examples.
\For{each source $g$ containing images}
\State Compute the VN score $v_i$ (\cref{eq:vn}) of each candidate.
\State Split $\mathcal C_g$ into $B$ groups by first-answer length; remove the lowest-scoring fraction $\alpha$ of each group to obtain $\mathcal A_g$.
\EndFor
\State For text-only data, set $\mathcal A_g=\mathcal D_g$.
\State Check $|\mathcal A_g|\geq k_g$; take $k_g$ examples from each $\mathcal A_g$ in the random order set by $\zeta$.
\State \Return $S_\zeta$ (\cref{eq:subset}).
\end{algorithmic}
\end{algorithm}

\begin{table*}[t]\centering\small\setlength{\tabcolsep}{6pt}
\caption{\textbf{Benchmark results at the 10\% budget.} Bold marks the best score in each row.}
\label{tab:family-envelope}
\begin{tabular}{@{}lrrrrrr@{}}\toprule
Benchmark & \method & Uniform & Source-sqrt & COINCIDE & DataTailor & LESS$^\dagger$\\\midrule
POPE & \textbf{86.85} & 84.64 & 84.90 & 85.23 & 83.71 & 82.95\\
GQA & \textbf{57.90} & 55.51 & 54.86 & 55.85 & 57.68 & 50.05\\
TextVQA & \textbf{55.08} & 53.33 & 53.23 & 54.13 & 53.60 & 53.58\\
ScienceQA-image & \textbf{68.32} & 66.86 & 66.90 & 66.40 & 67.67 & 67.91\\
MME-P & \textbf{1436.09} & 1347.93 & 1370.92 & 1413.09 & 1429.09 & 1057.11\\
MME-C & \textbf{369.29} & 308.09 & 314.64 & 293.57 & 330.83 & 257.50\\
SEED-image & 60.88 & 59.74 & 59.25 & 60.12 & \textbf{61.00} & 60.38\\
MMMU & \textbf{35.33} & 34.26 & 34.41 & 33.93 & 33.71 & \textbf{35.33}\\
MMBench & \textbf{59.78} & 58.52 & 59.27 & 59.18 & 59.07 & 58.59\\
LLaVA-Wild & \textbf{61.80} & 58.32 & 59.43 & 61.27 & 59.57 & 60.70\\
MM-Vet & 28.20 & 26.70 & 27.87 & \textbf{28.53} & 26.27 & 24.90\\
VizWiz & 45.19 & 40.85 & 40.51 & 41.56 & 43.25 & \textbf{45.51}\\
\bottomrule\end{tabular}

\end{table*}

\section{Experiments}
\label{sec:experiments}
\subsection{Experimental setup}
\label{sec:comparison}
\textbf{Model and data.}
We use LLaVA-1.5-7B~\cite{liu2024improved} and start from its checkpoint after the first training stage, which has trained only the projector that connects the vision encoder to the language model. This is the starting model $\theta_0$ of \cref{sec:method}. We then train it on examples selected from a pool of 660,763. The pool comes from six datasets, which \cref{sec:method} calls sources. They are COCO, GQA, OCR-VQA, TextVQA, Visual Genome, and a text-only dataset. The \emph{budget} is the share of the pool that a method may select. Our main budget is 10\%, which is $K=66{,}076$ examples, and we also report 5\% and 20\%. Every model is trained for one epoch on its selected set with LoRA~\cite{hu2022lora} at rank 128 and batch size 128. All methods share the same training and evaluation code.

\textbf{\method setting.}
\method follows \cref{sec:method} with these settings. We fit \cref{eq:response} on 42 pilots, each trained on 4,096 examples. Each dataset's proportion may fall to half or rise to twice its reference value ($\underline\rho_g=0.5$, $\overline\rho_g=2$), and the predicted loss of each other dataset may rise by at most 1\% ($\tau_t=0.01$). The filter splits each dataset into $B=10$ answer-length groups and removes the lowest-scoring 15\% of each ($\alpha=0.15$). We call the number of examples taken from a dataset its \emph{count}. \method uses \emph{fitted counts}, which are the counts chosen by its first step. \Cref{sec:components} also tests two simpler choices. \emph{Reference counts} are the counts of a random draw from the pool, so each dataset keeps its share of the pool. \emph{Size-rule counts} are proportional to $|\mathcal D_g|^{0.75}$, where $|\mathcal D_g|$ is the size of dataset $g$, and they need no training runs.

\textbf{Benchmarks.}
We evaluate on eleven benchmarks. They give twelve scores, because MME reports one score for perception and one for cognition. Four benchmarks form our main set, namely POPE~\cite{li2023evaluating}, GQA~\cite{hudson2019gqa}, TextVQA~\cite{singh2019towards}, and ScienceQA-image~\cite{lu2022learn}. POPE asks whether a named object is in the image, and so tests whether the model reports objects that are absent. GQA asks about objects and their relations in a scene. TextVQA requires reading text in the image, and ScienceQA-image asks multiple-choice science questions that come with a picture. We call the plain average of their four scores the \emph{four-benchmark average}. The other seven benchmarks are MME~\cite{fu2023mme}, SEED-image~\cite{li2023seed}, MMMU~\cite{yue2024mmmu}, MMBench~\cite{liu2024mmbench}, LLaVA-Wild~\cite{liu2023visual}, MM-Vet~\cite{yu2024mmvet}, and VizWiz~\cite{gurari2018vizwiz}. They cover multiple-choice tests of perception and reasoning, open-ended answers, and questions about photos taken by blind people. GQA and TextVQA are also the names of two training datasets, but the benchmarks use their standard evaluation questions, which are separate from the training examples. An MME score is a sum with a maximum of 2,000 for perception and 800 for cognition, and every other score is in \%. When we compare two scores, we report the relative change in \%. For example, a method that raises a score from 50 to 51 gains 2\%.

\textbf{Compared methods.}
We compare \method with five methods. Uniform is random selection from the whole pool. Source-sqrt is also random, but it takes from each dataset in proportion to the square root of the dataset's size. COINCIDE~\cite{lee2024concept} is our adaptation of that method to this training setting. DataTailor~\cite{yu2025mastering} runs its official selection code on our pool. LESS$^\dagger$ is our approximation of LESS~\cite{xia2024less}. It uses compressed SGD gradients where the original uses Adam-based gradients. Each method trains on its own selected set and uses neither of our two steps. In the benchmark comparisons, each score of \method is the average over three runs with different seeds, and each score of a compared method is the average over its training runs. At the 5\% and 20\% budgets we compare with Uniform and with COINCIDE and DataTailor, which have the two highest four-benchmark averages among the other methods at 10\%. Two random seeds appear below. The \emph{selection seed} changes which examples are selected, and the \emph{training seed} changes the training run on a fixed selected set.

\begin{table}[b]\centering\small\setlength{\tabcolsep}{2pt}
\caption{\textbf{Benchmark results at the 5\% budget.} Bold marks the best score in each row.}
\label{tab:budget-5}
\begin{tabular}{@{}lrrrr@{}}\toprule
Benchmark & \method & Uniform & COINCIDE & DataTailor\\\midrule
POPE & \textbf{85.29} & 84.25 & 85.10 & 82.93\\
GQA & 54.22 & 52.77 & 53.51 & \textbf{54.33}\\
TextVQA & \textbf{53.50} & 52.15 & 51.35 & 50.87\\
ScienceQA-image & \textbf{67.13} & 65.74 & 66.32 & 66.82\\
MME-P & 1311.85 & 1309.21 & \textbf{1312.94} & 1310.02\\
MME-C & \textbf{353.21} & 296.19 & 292.26 & 311.07\\
SEED-image & 58.98 & 57.79 & 57.13 & \textbf{60.20}\\
MMMU & \textbf{36.33} & 33.96 & 34.00 & 34.00\\
MMBench & \textbf{57.91} & 56.15 & 55.75 & 57.28\\
LLaVA-Wild & 62.00 & 60.80 & 61.90 & \textbf{63.30}\\
MM-Vet & 27.80 & 24.20 & \textbf{29.80} & 26.50\\
VizWiz & 40.57 & 39.15 & 38.75 & \textbf{43.43}\\
\bottomrule\end{tabular}

\end{table}

\begin{figure*}[t]\centering
\includegraphics[width=\textwidth]{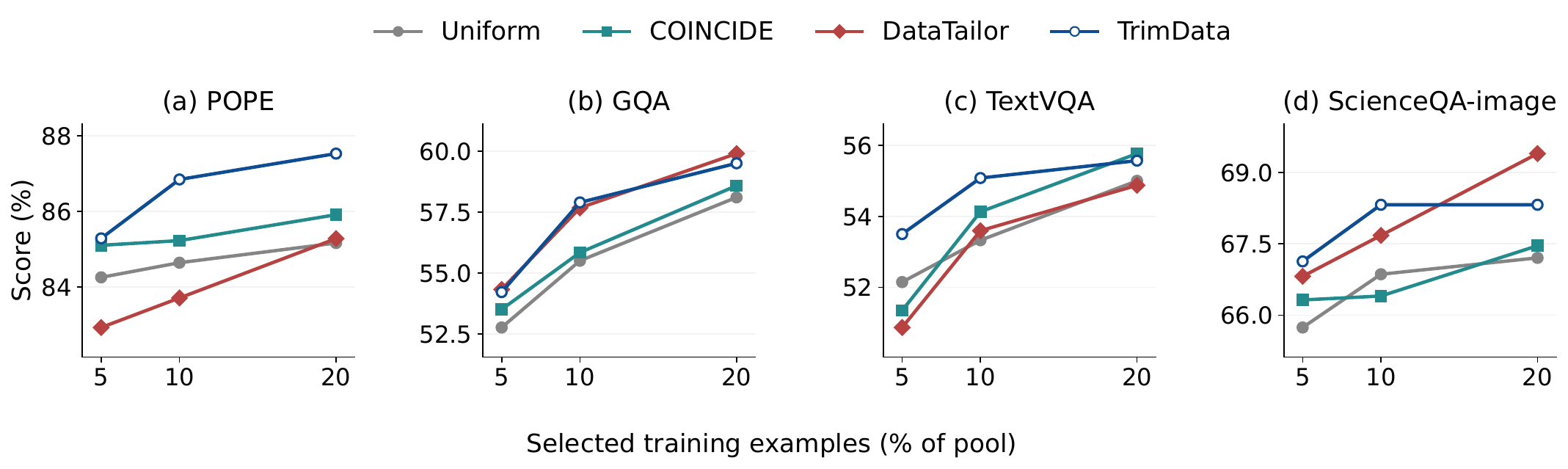}
\caption{\textbf{Scores on the four main benchmarks at 5\%, 10\%, and 20\% budgets.} Hollow blue markers show \method and filled markers show the compared methods.}
\label{fig:budget}\end{figure*}

\subsection{Benchmark results}
\textbf{Results at the 10\% budget.}
\method scores above Uniform on all twelve measures in \cref{tab:family-envelope}, with relative gains from 1.91\% to 19.86\%. It leads all compared methods on eight measures, including the four main benchmarks, and ties with LESS$^\dagger$ on MMMU.

\textbf{Gains vary by benchmark.}
The gain over Uniform varies by benchmark. It is largest on MME cognition and VizWiz, at 19.86\% and 10.62\% relative, and smallest on SEED-image and MMBench, at 1.91\% and 2.15\%.

\textbf{Where \method is not first, it is close.}
DataTailor leads on SEED-image, COINCIDE on MM-Vet, and LESS$^\dagger$ on VizWiz. \method is within 1.2\% of the leading score on each.

\begin{figure*}[t]\centering
\includegraphics[width=\textwidth]{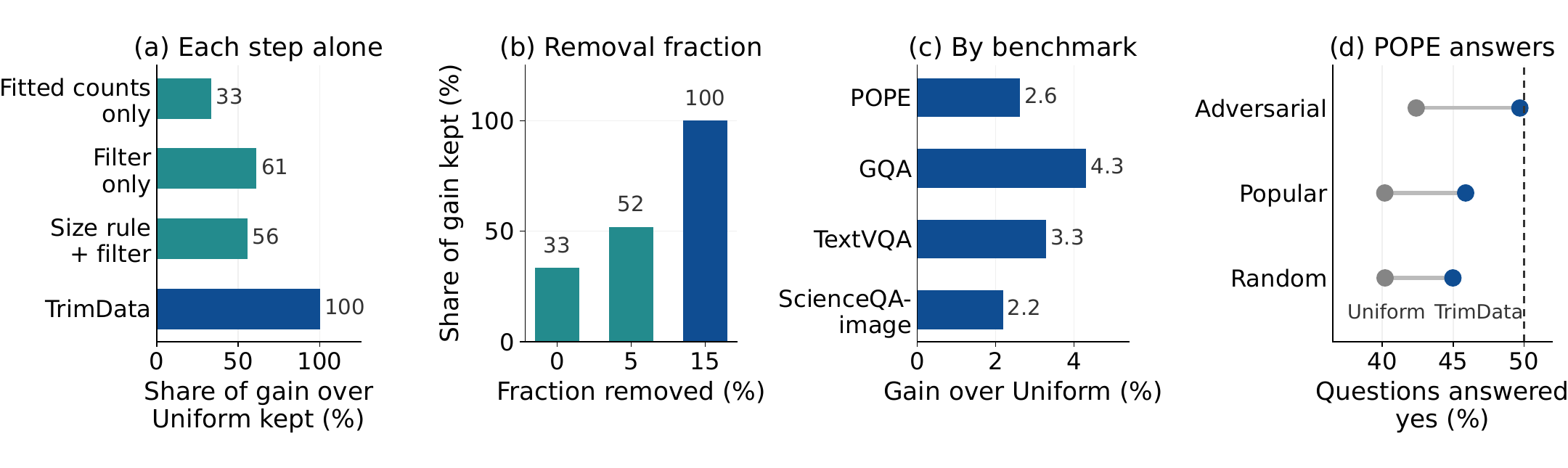}
\caption{\textbf{Component analysis at the 10\% budget.} (a) Share of \method's gain over Uniform in the four-benchmark average that remains with the fitted counts only, with the filter only (reference counts), and with size-rule counts and the filter. (b) The same share for other removal fractions, where 0\% means no filter. (c) Relative gain of \method over Uniform on the four main benchmarks. (d) Share of questions answered yes on the three POPE subsets. Half of the questions in each subset have the answer yes (dashed line).}
\label{fig:diagnostics}\end{figure*}

\textbf{No competitor is strong everywhere.}
Each of the other methods does well on some benchmarks and poorly on others. DataTailor is the strongest of them on GQA and MME, COINCIDE on POPE and TextVQA, and LESS$^\dagger$ on ScienceQA-image, and each of the three falls below Uniform elsewhere. These methods also take very different amounts from each dataset, and a larger amount does not reliably help on the matching benchmark. TextVQA examples make up 3.32\% of the pool, 4.30\% of DataTailor's selected set and only 1.98\% of COINCIDE's, yet COINCIDE scores higher on the TextVQA benchmark. The score also depends on which examples are taken and on what the rest of the selected set contains.

\textbf{Other budgets.}
A smaller budget leaves less room for a poor choice, so it is a harder test. The advantage over random selection holds when the budget is halved. At 5\% (\cref{tab:budget-5}), \method again improves on Uniform on all twelve scores, by 0.20\% to 19.25\%, and again no other method does. COINCIDE falls below Uniform on five scores and DataTailor on two. Both fall below it on TextVQA, where \method gains 2.59\%. \method has the highest score on six of the twelve. \Cref{fig:budget} follows the four main benchmarks from 5\% to 20\%. \method stays above Uniform on all four at every budget, and it has the highest POPE score at every budget. At 20\% the lead on the other three is shared. COINCIDE is slightly ahead on TextVQA, and DataTailor leads on GQA and ScienceQA-image. The figure also shows what selection saves. \method at 10\% matches or exceeds Uniform at 20\% on POPE, TextVQA and ScienceQA-image, so on these benchmarks a selected tenth of the pool is worth as much as a random fifth. GQA is the exception, where every method keeps improving with more data.

\subsection{Component analysis}
\label{sec:components}
We next ask where the gain comes from. For this we train further models at the 10\% budget, each with one part of \method removed or changed (\cref{fig:diagnostics}). Each setting is trained with three training seeds. We compare runs that have the same training seed, and report how much of \method's gain over Uniform each setting keeps.

\textbf{Both steps are needed.}
Neither step alone reaches the gain of the two together (\cref{fig:diagnostics}a). The fitted counts without the filter keep 33\% of \method's gain over Uniform, and the filter with reference counts keeps 61\%. The filter accounts for the larger share, and the fitted counts add to it. The two shares add up to almost the whole gain, which is what we would expect if the steps act on different things. The first changes how much each dataset contributes, and the second changes which examples represent it.

\textbf{The filter helps through what it removes.}
The filter can only choose among the examples that were scored, which are a part of the pool. Its gain could therefore come from this part of the pool and not from the scores. To test this, we draw at random from the same scored examples and apply no filter. This draw scores about the same as Uniform, and adding the filter improves on it for every training seed. The gain therefore comes from which examples the filter removes.

\textbf{A moderate removal fraction is best.}
The visual-necessity score is good at finding a small set of examples to drop, but it is not a ranking of how useful the rest are. Removing 5\% of each answer-length group keeps about half of the gain (\cref{fig:diagnostics}b). Removing 30\% does worse than using no filter at all. The lowest-scoring examples are ones that training can do without, but removing more starts to discard examples that the model needs. This is why \method uses the score only to drop the lowest-scoring examples and then samples the rest at random (\cref{sec:construction}).

\textbf{Fitted counts beat simple rules.}
The short training runs make the first step costly, so the fitted counts should do better than counts that cost nothing. They do. With the same filter, replacing the fitted counts with reference counts or with size-rule counts gives up about 40\% of the gain (\cref{fig:diagnostics}a), and it lowers the average for all three training seeds. The size rule does no better than the reference counts. It moves the counts away from the pool shares, but in a direction set by dataset size alone. Changing the counts helps only when the change follows what the pilots measure.

\textbf{Where the POPE gain comes from.}
The gain over Uniform holds on each main benchmark (\cref{fig:diagnostics}c), and POPE shows how the selected data changes the model's answers. It asks yes-or-no questions about whether an object is in the image. The model trained on the Uniform set says yes too rarely. Half of POPE's questions have the answer yes, but this model answers yes to only 40\% to 42\% of them, so it misses objects that are present. The model trained on the \method set answers yes to 45\% to 50\% (\cref{fig:diagnostics}d). It finds 82.9\% of the objects that are present, against 75.3\% for Uniform. It also reports somewhat more objects that are absent, but its F1 score is higher on all three POPE subsets.

\subsection{What the fitted function chooses}
\label{sec:fitted}
\begin{figure}[t]\centering
\includegraphics[width=\linewidth]{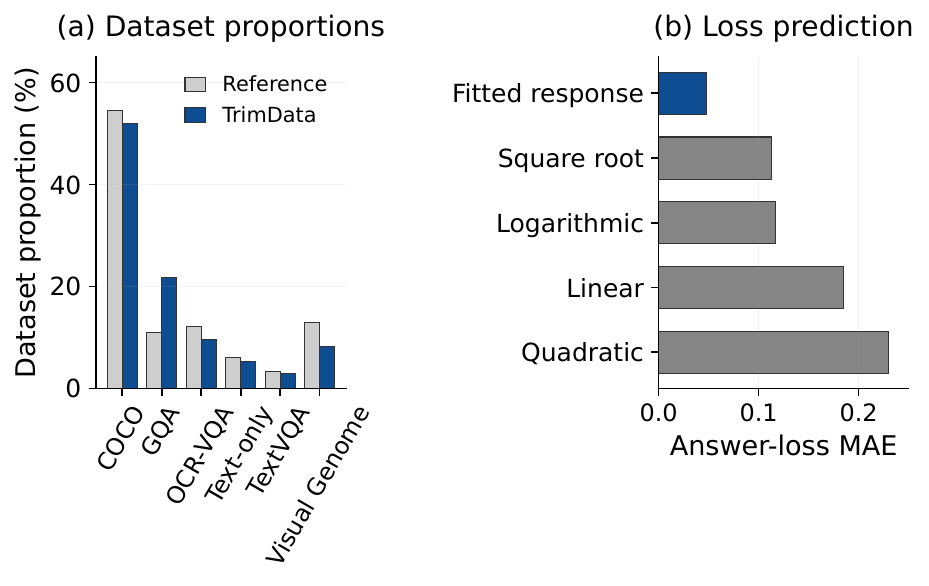}
\caption{\textbf{Fitted dataset counts and loss prediction.} (a) Share of each dataset in the selected set under the reference counts and under the counts chosen by \method, at the same budget of 66,076 examples. (b) Mean absolute error of the predicted losses on mixtures that were left out of the fit. Pilots that share a mixture are left out together. \method uses the fitted function in \cref{eq:response}, labelled fitted response. The alternatives add a separate square-root or logarithmic term for each dataset, or use a linear or quadratic polynomial of the mixture.}
\label{fig:pilot}\end{figure}

\textbf{Loss prediction.}
The fitted counts are only as good as the loss predictions behind them, so we test the predictions on mixtures that the fit has not seen. We set aside all pilots (the short training runs of \cref{sec:allocation}) that share one mixture of datasets, fit the function on the remaining pilots, and predict the losses of the ones set aside. We repeat this for every mixture. Our function predicts these losses with less than half the error of every alternative (\cref{fig:pilot}b). Its mean absolute error is 0.048, and the best alternative has 0.112. The linear and quadratic polynomials do worst. The two closest alternatives give each dataset its own curve of diminishing returns and add the curves. Our function first adds up the data from all datasets, each with its own weight, and then applies diminishing returns once to the sum. Data from one dataset can therefore stand in for data from another. The lower error suggests that this describes the pilots better, which supports the premise of \cref{sec:allocation}. What a dataset adds depends on what the rest of the training data already provides.

\begin{table}[t]\centering\small\setlength{\tabcolsep}{3pt}
\caption{\textbf{Counts for five datasets under \method at the 10\% budget.} Ratio is the chosen count divided by the reference count. Loss is the predicted change in each dataset's loss relative to the reference counts.}
\label{tab:quotas}
\begin{tabular}{@{}lrrrr@{}}\toprule
Dataset & Reference & \method & Ratio & Loss\\\midrule
COCO &36,001&34,377&0.955&$+0.13\%$\\
OCR-VQA &8,040&6,329&0.787&$+0.99\%$\\
Text-only &4,041&3,526&0.873&$+0.97\%$\\
TextVQA &2,249&1,981&0.881&$+0.50\%$\\
Visual Genome &8,530&5,433&0.637&$+0.92\%$\\\midrule
Subtotal &58,861&51,646&&\\
\bottomrule\end{tabular}

\end{table}

\textbf{Chosen counts.}
The chosen counts show the effect that motivates this paper, in which a dataset adds little because other data already covers its content. \Cref{tab:quotas} lists the counts. The largest part of the examples \method gives up comes from Visual Genome, which loses 36\% of its reference count. OCR-VQA loses 21\%, and COCO, the largest dataset, loses under 5\%. Visual Genome can lose the most because its predicted loss still rises by less than 1\%.

\subsection{A larger model and selection cost}
\label{sec:cost}
\textbf{A larger model.}
A selection is more useful if it does not have to be repeated for every model. We therefore train LLaVA-1.5-13B on the sets selected with the 7B model, without running selection again (\cref{tab:thirteen-transfer}). At the 5\% budget, \method improves on Uniform on POPE, GQA, ScienceQA-image and MMMU, by 0.59\% to 6.97\%, and is 0.50\% lower on TextVQA. Against the published selectors at the same budget, \method is higher than COINCIDE on POPE, GQA and ScienceQA-image and higher than DataTailor on POPE, TextVQA and ScienceQA-image, while DataTailor is higher on GQA and COINCIDE on TextVQA. This is first evidence that a selection made with the smaller model stays useful for the larger one.

\begin{table}[!h]\centering\small\setlength{\tabcolsep}{3.5pt}
\caption{\textbf{LLaVA-1.5-13B trained on the 5\% sets selected with the 7B model.} SQA-img denotes ScienceQA-image. \method gives the per-benchmark best of the evaluated configurations; Uniform, COINCIDE and DataTailor are single runs with their own selected sets. The last row is the relative change of \method from Uniform.}
\label{tab:thirteen-transfer}
\begin{tabular}{@{}lrrrrr@{}}\toprule
Method & POPE & GQA & TextVQA & SQA-img & MMMU\\\midrule
Uniform &85.76&53.82&55.73&68.57&35.00\\
COINCIDE &85.77&55.04&55.67&68.82&35.44\\
DataTailor &83.88&57.06&54.77&69.46&35.11\\
\method &86.27&55.67&55.45&69.86&37.44\\\midrule
Change (\%) &$+0.59$&$+3.44$&$-0.50$&$+1.88$&$+6.97$\\
\bottomrule\end{tabular}

\end{table}

\textbf{Cost of selection.}
The cost of selection is paid once. Selection used 73.5 GPU-hours on L40S GPUs. Of these, 41.0 went to the 42 pilots, 0.95 to the scoring model, and 31.6 to scoring 186,105 examples with the real and the gray image. The pilots do not depend on one another, so they can run in parallel, and each takes about one GPU-hour. The same pilots and scores are reused for the 5\% and 10\% budgets and for the 13B model.

\begingroup
\makeatletter
\def\cvprsection{\@startsection{section}{1}{\z@}
  {-5pt plus -1pt minus -1pt}{4pt}{\large\bf}}
\makeatother
\section{Conclusion}
We introduced \method to select visual instruction data by answering two questions. How much should each dataset contribute to the training set, and which examples should represent it? The method uses short training runs to estimate how the datasets work together, then uses image comparisons to filter examples within each dataset. This gives the two measurements different roles. The first considers what a dataset adds to the mixture. The second considers how much the image helps the model predict an answer. Keeping these decisions explicit makes it possible to study and improve each part of selection. A limitation of this work is that the selected data remain fixed during training, even though the model's learning needs may change. A useful next step is to revisit the selection as the model learns, particularly when new datasets become available or the intended tasks change. Extending the approach to video and audio would also require measurements that capture information spread across time, rather than relying on a single image comparison.
\endgroup

{
    \footnotesize
    \bibliographystyle{ieeenat_fullname_citation_order}
    \bibliography{main}
}
\clearpage
\onecolumn
\appendix
\section*{Appendix}
\addcontentsline{toc}{section}{Appendix}
\section{TrimData and Its Controls}
\label{app:configurations}
\method follows \cref{sec:method}. It chooses how many examples to take from each dataset, removes the lowest-scoring 15\% in each answer-length group, and draws at random from the examples that remain. The controls change the dataset counts, the filter, or the way examples are sampled.

\textbf{Dataset counts.} Fitted counts come from \cref{eq:allocation}. Reference counts come from a random draw from the full pool. The size rule takes from each dataset in proportion to $|\mathcal D_g|^{0.75}$, rounded to whole examples.

\textbf{Visual filtering.} With filtering on, we remove 5\%, 15\%, or 30\% of the lowest-scoring examples in each answer-length group using \cref{eq:vn}. Training uses the entire example.

\textbf{Clustering.} The coarse control groups representations of images and questions into 32 clusters and gives each cluster a share proportional to the square root of its size, up to the number of examples available. It samples randomly within each cluster. The fine control uses 10,000 clusters as described in \cref{app:coverage-operator}.

\section{Properties of the Fitted Loss}
\subsection{How the loss changes as the mixture changes}
For a fixed target dataset, write $L(w)=c-d\log z$ with $z=\epsilon+T^\top w$, $d>0$, $\epsilon>0$, and $T\geq0$. Then $z>0$ for every nonnegative $w$. The first and second derivatives are $\partial_gL=-dT_g/z$ and $\partial_{gh}L=dT_gT_h/z^2$. Since $a^\top\nabla^2L\,a=d(a^\top T)^2/z^2\geq0$ for any $a$, the loss is convex. The Hessian has rank at most one.

Let $U(w)=L(u)-L(w)$ be the predicted loss reduction from the reference proportions $u$. Since $\partial_{gh}U\leq0$, data from two sources contributes to the same diminishing-returns curve. For a small change $\Delta=w-u$, with $z_0=\epsilon+T^\top u$, a Taylor expansion gives
\begin{equation}
U(u+\Delta)=\frac{d}{z_0}T^\top\Delta
-\frac{d}{2z_0^2}(T^\top\Delta)^2
+\frac{d}{3z_0^3}(T^\top\Delta)^3+O(\|\Delta\|^4).
\end{equation}
The same fitted parameters determine all three terms. The expansion describes changes in dataset proportions and treats examples from the same dataset alike.

At a fixed budget, shifting a small share from dataset $h$ to dataset $g$ gives the directional derivative $-d(T_g-T_h)/z$. Its sign depends on the two fitted weights. This is a prediction about answer loss.

\subsection{Equivalent linear program}
\textbf{Proposition.} Fix the fitted parameters, with $d_t>0$ and positive log arguments. Minimizing the target loss over the source-share constraints and loss limits $L_t(w)\leq B_t$ gives the same solutions as maximizing $T_{t_\star}^\top w$ under the same share constraints and the linear inequalities $T_t^\top w\geq\exp((c_t-B_t)/d_t)-\epsilon_t$.

\textbf{Proof.} The logarithm increases with its argument, so lowering the target loss is equivalent to increasing $T_{t_\star}^\top w$. Rearranging and exponentiating each loss limit gives the stated linear inequality. The two problems therefore rank the same feasible proportions in the same order. $\square$

The equivalence applies to continuous proportions. A constant loss ($d_t=0$) either satisfies its limit for every mixture or makes the problem infeasible. We use Nelder-Mead to find the proportions numerically and check the constraints again after rounding.

\subsection{Different weights can give the same predictions}
Fix $\mathbf1^\top w=1$ and set the target dataset's own weight to $T_t=1$. For $a>0$ sufficiently close to one, take $T'=aT+(1-a)\mathbf1$, $\epsilon'=a\epsilon+a-1$, and $c'=c+d\log a$. Whenever these parameters satisfy the original constraints, the new log argument is $\epsilon'+T'^\top w=a(\epsilon+T^\top w)$. The predicted loss stays the same and $T'_t=1$. Several sets of weights can therefore describe the same loss curve.

\section{Implementation Details}
\subsection{Starting model and training}
The 7B starting model combines Vicuna-7B-v1.5, a CLIP ViT-L/14 vision encoder that takes 336-pixel images, and the two-layer projector from the first stage of LLaVA training. We train the projector and LoRA adapters of rank 128, with LoRA alpha 256 and dropout 0.05. AdamW uses learning rates of $2\times10^{-4}$ for the adapters and $2\times10^{-5}$ for the projector, zero weight decay, cosine decay, and a warmup over 3\% of the updates. We train in FP16 with a maximum sequence length of 2,048 tokens. Each update combines batches of four examples until it reaches 128. At the 10\% budget, the 516 updates cover 66,048 of the 66,076 selected examples. The final 28 do not fill a batch. We use the same training code for all selectors.

We train on all turns of a selected example up to the token limit. The filter scores the first question and answer. The selection seed determines which examples are drawn, and the training seed controls randomness during training on that set.

\subsection{Pilot runs and dataset counts}
We allow each dataset's count to fall to half or rise to twice its reference count. For datasets protected by a loss limit in \cref{eq:allocation}, the largest allowed rise in predicted loss is 1\%.

Each pilot trains on 4,096 examples. We fit the loss curve by nonlinear least squares, starting from two initial sets of weights for transfer between datasets. The final fit uses 42 pilots covering 37 mixtures. The prediction comparison in the main paper uses a subset of 39 pilots covering 34 mixtures. Each validation fold leaves out every run with the same mixture.

We run Nelder-Mead from 40 fixed starting points. A softmax makes the proportions sum to one, and penalties of 1000 and 100 discourage violations of the count bounds and loss limits, respectively. After rounding to whole examples, we assign the remainder to COCO and check the counts against the constraints.

\begin{center}\begin{minipage}{\linewidth}\centering\small
\captionof{table}{Dataset counts at the 10\% budget. The ratio divides each fitted count by its reference count. The last column gives the fitted model's predicted change in answer loss relative to the reference.}
\begin{tabular}{@{}lrrrr@{}}\toprule
Dataset & Reference count & Fitted count & Ratio & Predicted loss change (\%)\\\midrule
COCO &36,001&34,377&0.955&+0.129\\
GQA &7,215&14,430&2.000&$-5.800$\\
OCR-VQA &8,040&6,329&0.787&+0.991\\
Text-only &4,041&3,526&0.873&+0.974\\
TextVQA &2,249&1,981&0.881&+0.498\\
Visual Genome &8,530&5,433&0.637&+0.916\\\midrule
Total &66,076&66,076&&\\\bottomrule
\end{tabular}

\end{minipage}\end{center}
Figure~\ref{fig:pilot}(a) shows the changes in dataset proportions.

For the refitted curve, the linear program gives a minimum predicted target loss of 0.37226566. The counts used in the runs give 0.37226918.

\subsection{Scoring and filtering examples}
For each dataset with images, we form ten groups by answer length and remove 15\% of each group. The gray replacement is a $336\times336$ image with RGB value $(122,116,104)$.

We train the scoring model for 32 updates with training seed 17 on roughly equal counts from the six datasets (683 each from COCO, GQA, OCR-VQA, and text-only, and 682 each from TextVQA and Visual Genome). This single model scores all candidates. The loss curve uses a separate set of 42 pilots.

We exclude the held-out reference examples and any example that shares one of their 1,280 images. We also exclude the 4,096 examples used to train the scoring model. Other examples that share a scoring-pilot image can still be drawn. From each dataset with images we sample, without replacement, three times its reference count at the 10\% budget.
\begin{center}\begin{minipage}{\linewidth}\centering\small
\captionof{table}{Number of scored examples from each dataset at 10\%. All selection seeds draw from the same 186,105 candidates. The filter applies to examples with images.}
\begin{tabular}{@{}lrrrrr@{}}\toprule
Dataset&COCO&GQA&OCR-VQA&TextVQA&Visual Genome\\\midrule
Training examples&108,003&21,645&24,120&6,747&25,590\\\bottomrule
\end{tabular}

\end{minipage}\end{center}
We use the Vicuna-v1 prompt format and average the loss over the first answer and its end-of-sequence token. Both images go through the same preprocessing. To form the ten groups, we count whitespace-separated words in the first answer and break length ties by example ID. For a group of $n_b$ examples, we remove the lowest $\lfloor0.15n_b\rfloor$ scores.

The 5\% runs reuse these candidates. The 20\% runs require additional examples to be scored.

\subsection{Clustering controls}
\label{app:coverage-operator}
For the fine-clustering control, we normalize the CLIP representations of the image, question, and answer separately, join them, and normalize the combined vector. We use zeros for the image in text-only examples. We group these vectors into 10,000 clusters using cosine similarity. For cluster $c$ with $n_c$ members, centroid $\mu_c$, and member vectors $f_i$, we compute
\begin{equation}
\rho_c=\frac{1}{n_c}\sum_{i\in c}f_i^\top\mu_c,\quad
\tau_c=\frac14\sum_{j\in N_4(c)}\mu_c^\top\mu_j,
\label{eq:clusters}
\end{equation}
Here $N_4(c)$ contains the four nearest other centroids. The quantities $\rho_c$ and $\tau_c$ are the average similarity to the cluster's own members and to the four neighboring centroids, respectively. We set the cluster weights to
\begin{equation}
\pi_c\propto\exp\left(\frac{\tau_c}{0.1\max(\rho_c,10^{-6})}\right).
\end{equation}
Within each dataset we divide its count among clusters in proportion to these weights, up to the number of available examples in each cluster. We round the counts to sum to $k_g$ and draw examples at random within each cluster. The weights adapt COINCIDE's approach to balancing cluster density and transferability~\cite{lee2024concept}.

We use seed 1234 and 30 clustering updates. Empty clusters are assigned randomly sampled feature vectors. Features and centroids are stored in FP16. Every dataset uses the same weights, and the selection seed determines the draw within each cluster.

\subsection{Results with fine clustering}
At the 10\% budget and the same selection seed, adding fine clustering changes the four-benchmark average from 65.54\% to 65.41\%. The average rises for two training seeds and falls for one. The training-seed standard deviation rises from 0.04 to 0.42. Results on the additional benchmarks vary by task across the two runs with scores.

\section{Evaluation and Reporting}
\label{app:reporting-rule}
The four-benchmark average uses the four scores for the setting and seeds shown. Baselines use their own selected sets. LESS$^\dagger$ is the approximation described in the main paper. We average baseline scores where multiple runs are available. Bold marks the leading entry in each row. The ablation tables report the settings they test, and a dash indicates an unavailable score.

In the comparison tables, each setting names the rule for dataset counts and the filter's removal fraction. The global setting searches for dataset counts across the range covered by the pilot runs. The ablation tables give the clustering results and other controls.

\subsection{Transfer to LLaVA-1.5-13B}
We train LLaVA-1.5-13B on the sets selected with the 7B model. At 20\%, fitted counts with the 15\% filter give a four-benchmark average of 68.86\%.

\begin{center}\begin{minipage}{\linewidth}\centering\small
\setlength{\tabcolsep}{4pt}
\captionof{table}{\textbf{LLaVA-1.5-13B at 5\%.}}
\label{tab:thirteen-full}
\begin{tabular}{@{}lrlrrr@{}}\toprule
Score & \method & Counts, filter & Uniform & COINCIDE & DataTailor\\\midrule
POPE & \textbf{86.27} & Fitted, 15\% & 85.76 & 85.77 & 83.88\\
GQA & 55.67 & Fitted, off & 53.82 & 55.04 & \textbf{57.06}\\
TextVQA & 55.67 & Fitted, 15\% & \textbf{55.73} & 55.67 & 54.77\\
ScienceQA-image & \textbf{69.86} & Size rule, off & 68.57 & 68.82 & 69.46\\
Four-benchmark average & \textbf{66.68} & Fitted, 15\% & 65.97 & 66.32 & 66.29\\
MME-P & \textbf{1453.83} & Fitted, 5\% & 1377.48 & 1390.06 & 1388.52\\
MME-C & \textbf{343.21} & Reference, 15\% & 328.93 & 313.93 & 281.43\\
SEED-image & 62.79 & Fitted, 15\% & 61.39 & 61.31 & \textbf{63.21}\\
MMMU & \textbf{37.44} & Size rule, 15\% & 35.00 & 35.44 & 35.11\\
MMBench & 60.80 & Fitted, 15\% & 59.61 & 59.10 & \textbf{61.48}\\
LLaVA-Wild & 63.70 & Fitted, off & 60.80 & 60.00 & \textbf{64.70}\\
MM-Vet & \textbf{30.60} & Global, off & 30.00 & 29.80 & 29.20\\
VizWiz & 47.44 & Size rule, off & 38.99 & 39.35 & \textbf{47.97}\\
\bottomrule\end{tabular}
\end{minipage}\end{center}

\begin{center}\begin{minipage}{\linewidth}\centering\small
\setlength{\tabcolsep}{4pt}
\captionof{table}{\textbf{LLaVA-1.5-13B at 10\%.}}
\begin{tabular}{@{}lrlrrr@{}}\toprule
Score & \method & Counts, filter & Uniform & COINCIDE & DataTailor\\\midrule
POPE & \textbf{87.15} & Size rule, 15\% & 85.49 & 86.18 & 84.74\\
GQA & \textbf{59.26} & Global, off & 57.12 & 57.89 & 59.17\\
TextVQA & 56.63 & Reference, 15\% & 55.74 & \textbf{57.12} & 56.09\\
ScienceQA-image & 70.10 & Global, off & 69.31 & \textbf{70.15} & 69.86\\
Four-benchmark average & 67.77 & Fitted, 15\% & 66.91 & \textbf{67.84} & 67.46\\
MME-P & \textbf{1507.23} & Fitted, 5\% & 1408.68 & 1462.95 & 1430.91\\
MME-C & \textbf{328.57} & Fitted, 15\% & 259.29 & 326.07 & 296.79\\
SEED-image & 63.87 & Fitted, off & 63.54 & 63.53 & \textbf{64.34}\\
MMMU & \textbf{37.11} & Fitted, off & 35.89 & 35.89 & 35.89\\
MMBench & 62.16 & Fitted, 5\% & 60.88 & 62.33 & \textbf{62.67}\\
LLaVA-Wild & \textbf{65.30} & Fitted, 30\% & 61.50 & 63.20 & 64.00\\
MM-Vet & 31.90 & Size rule, off & 28.60 & \textbf{32.30} & 30.70\\
VizWiz & 47.75 & Fitted, off & 43.30 & 47.46 & \textbf{48.15}\\
\bottomrule\end{tabular}
\end{minipage}\end{center}

\begin{center}\begin{minipage}{\linewidth}\centering\small
\setlength{\tabcolsep}{4pt}
\captionof{table}{\textbf{LLaVA-1.5-13B at 20\%.}}
\label{tab:thirteen-twenty}
\begin{tabular}{@{}lrlrrr@{}}\toprule
Score & \method & Counts, filter & Uniform & COINCIDE & DataTailor\\\midrule
POPE & \textbf{87.65} & Fitted, 15\% & 86.61 & 86.45 & 86.17\\
GQA & \textbf{61.19} & Global, off & 59.02 & 60.16 & 60.62\\
TextVQA & \textbf{57.94} & Global, off & 57.60 & 57.73 & 57.73\\
ScienceQA-image & \textbf{71.64} & Fitted, off & 71.15 & 69.61 & 69.26\\
Four-benchmark average & \textbf{68.86} & Fitted, 15\% & 68.59 & 68.49 & 68.45\\
MME-P & \textbf{1539.72} & Fitted, off & 1459.43 & 1536.39 & 1467.66\\
MME-C & 318.57 & Size rule, off & \textbf{332.14} & 326.79 & 303.21\\
SEED-image & \textbf{65.76} & Fitted, off & 65.12 & 64.81 & 65.55\\
MMMU & \textbf{38.33} & Fitted, 5\% & 35.11 & 36.11 & 36.67\\
MMBench & 63.61 & Fitted, 5\% & 62.16 & 64.03 & \textbf{65.90}\\
LLaVA-Wild & 65.90 & Fitted, 30\% & 65.30 & 64.60 & \textbf{66.50}\\
MM-Vet & \textbf{33.30} & Reference, 15\% & 29.40 & 31.10 & 31.70\\
VizWiz & \textbf{50.32} & Size rule, off & 47.19 & 48.60 & 45.17\\
\bottomrule\end{tabular}
\end{minipage}\end{center}

\begin{center}\begin{minipage}{\linewidth}\centering\small
\setlength{\tabcolsep}{4pt}
\captionof{table}{\textbf{Fixed components at 13B and 20\%.} The filter removes 15\% when enabled.}
\begin{tabular}{@{}lrrrrr@{}}\toprule
Configuration & POPE & GQA & TextVQA & ScienceQA-image & Mean\\\midrule
Fitted counts with filtering & 87.65 & 60.10 & 57.63 & 70.05 & 68.86\\
Fitted counts without filtering & 86.09 & 60.65 & 56.68 & 71.64 & 68.77\\
Reference counts with filtering & 87.43 & 59.43 & 57.18 & 70.50 & 68.64\\
\bottomrule\end{tabular}
\end{minipage}\end{center}
\begin{center}\begin{minipage}{\linewidth}\centering\small
\setlength{\tabcolsep}{4pt}
\captionof{table}{\textbf{Additional 13B controls at 10\%.} The evaluation covers 28,505 questions across the four benchmarks.}
\begin{tabular}{@{}lrrrrr@{}}\toprule
Configuration & POPE & GQA & TextVQA & ScienceQA-image & Mean\\\midrule
Doubled GQA with filtering & 86.81 & 58.52 & 56.46 & 70.25 & 68.01\\
Reference counts with clustering and filtering & 86.80 & 56.59 & 57.07 & 70.40 & 67.72\\
\bottomrule\end{tabular}
\end{minipage}\end{center}

\subsection{Benchmarks and scoring}
We score 8,910 POPE, 12,578 GQA, 5,000 TextVQA, and 2,017 ScienceQA-image questions. For GQA, we lowercase the prediction and remove trailing periods before checking for an exact answer match. For TextVQA, we use the official scoring rule, which gives credit based on the reference answers. POPE and ScienceQA-image use their standard scoring rules. The four-benchmark average weights these benchmarks equally.

The other benchmarks are MME~\cite{fu2023mme}, SEED-image~\cite{li2023seed}, MMMU~\cite{yue2024mmmu}, MMBench~\cite{liu2024mmbench}, LLaVA-Wild~\cite{liu2023visual}, MM-Vet~\cite{yu2024mmvet}, and VizWiz~\cite{gurari2018vizwiz}. MME reports perception and cognition in points. Other scores are percentages. The LLaVA-Wild and MM-Vet scores use GPT-4o-2024-08-06 as the judge. We score VizWiz locally using the public test answers. MMBench uses CircularEval, which groups 4,532 rotated prompts into 1,176 original questions. We average only runs that use the same questions and scoring rules.

\subsection{POPE accuracy, precision, and recall}
\label{app:pope-behavior}
POPE asks whether an object is present. We report accuracy, precision, recall, F1, and the share of affirmative answers for each split. The results average six paired runs, with selection seeds 1235 and 1236 and training seeds 17, 29, and 43. These are the pairs with all five measures available for both methods. Recall is the same across splits because they share the positive questions.
\begin{center}\begin{minipage}{\linewidth}\centering\small
\captionof{table}{POPE results in percent. Each cell averages the six paired runs.}
\begin{tabular}{@{}llrrrrr@{}}\toprule
Split & Configuration & Accuracy & F1 & Precision & Recall & Yes answers\\\midrule
Adversarial & Uniform & 82.88 & 81.46 & 88.85 & 75.27 & 42.39\\
Adversarial & \method & 83.24 & 83.19 & 83.48 & 82.94 & 49.71\\
Popular & Uniform & 85.10 & 83.46 & 93.73 & 75.27 & 40.17\\
Popular & \method & 87.06 & 86.51 & 90.43 & 82.94 & 45.88\\
Random & Uniform & 85.86 & 84.57 & 96.55 & 75.27 & 40.19\\
Random & \method & 88.98 & 88.58 & 95.06 & 82.94 & 44.98\\
\bottomrule\end{tabular}
\end{minipage}\end{center}

\subsection{Same-checkpoint reproducibility check}
We generated all 28,505 answers on an A100 using the same Uniform and DataTailor checkpoints as on the L40S. The scores differed by less than 0.30 on each benchmark and less than 0.10 on the four-benchmark average, on a scale from 0 to 100. The local checks on the other benchmarks also fell within their specified tolerances. The reported A100 scores are the values measured on that hardware.

\subsection{Uncertainty across seeds}
The comparison between a fixed \method setting and Uniform uses three selection seeds, each with three matching training seeds. We average the paired differences within each selection seed and compute the interval from the three resulting averages. The other rows pair runs by training seed. The intervals use Student's $t$ distribution and are unadjusted for multiple comparisons.
\begin{center}\begin{minipage}{\linewidth}\centering\small
\captionof{table}{Paired differences in the four-benchmark average, on a scale from 0 to 100, with 95\% intervals. We subtract the second setting from the first. The 10\% comparisons shown by training seed use selection seed 1234. The filtered runs share a scoring model and candidate pool.}
\begin{tabular}{@{}llrr@{}}\toprule
Contrast & Pairing & Mean change & 95\% interval\\\midrule
\method $-$ Uniform &3 selection seeds&+0.54&[$-0.10$,1.18]\\
\method $-$ \method{} (filter off) &3 training seeds&+0.36&[$-0.30$,1.02]\\
Filter $-$ random draw, reference counts &3 training seeds&+0.26&[0.006,0.51]\\
Random draw from scored candidates $-$ Uniform &3 training seeds&+0.08&[$-0.17$,0.34]\\
\method $-$ COINCIDE, 5\% &3 paired training seeds&+0.20&[$-0.48$,0.89]\\
\method $-$ DataTailor &3 training seeds&$-0.12$&[$-1.37$,1.13]\\
5\% vs. 15\% removed &3 training seeds&$-0.26$&[$-1.00$,0.47]\\
30\% vs. 15\% removed &3 training seeds&$-0.87$&[$-1.09$,$-0.65$]\\
Fine clustering $-$ \method &3 training seeds&$-0.13$&[$-1.27$,1.00]\\\bottomrule
\end{tabular}

\end{minipage}\end{center}

\section{LLaVA-1.5-7B Benchmark Results}
Scores also shown in the main paper use the same values here. The tables add settings, seeds, and further results. At 5\% and 20\%, COINCIDE selects 33,038 and 132,152 examples, while the other selectors use 33,032 and 132,147. At 10\%, DataTailor selects 66,071 compared with 66,076 for the other methods. Baseline scores include compatible A100 evaluations.

\begin{center}\begin{minipage}{\linewidth}\centering\small
\setlength{\tabcolsep}{4pt}
\captionof{table}{\textbf{LLaVA-1.5-7B at 5\%.}}
\begin{tabular}{@{}lrlrrr@{}}\toprule
Score & \method & Counts, filter & Uniform & COINCIDE & DataTailor\\\midrule
POPE & \textbf{85.29} & Fitted, 15\% & 84.25 & 85.10 & 82.93\\
GQA & \textbf{54.67} & Global, off & 52.77 & 53.51 & 54.33\\
TextVQA & \textbf{53.50} & Size rule, 15\% & 52.15 & 51.35 & 50.87\\
ScienceQA-image & \textbf{67.48} & Fitted, 5\% & 65.74 & 66.32 & 66.82\\
Four-benchmark average & \textbf{64.65} & Fitted, 5\% & 63.73 & 64.07 & 63.74\\
MME-P & \textbf{1321.25} & Size rule, off & 1309.21 & 1312.94 & 1310.02\\
MME-C & \textbf{353.21} & Size rule, 15\% & 296.19 & 292.26 & 311.07\\
SEED-image & 58.98 & Size rule, 15\% & 57.79 & 57.13 & \textbf{60.20}\\
MMMU & \textbf{36.33} & Size rule, 15\% & 33.96 & 34.00 & 34.00\\
MMBench & \textbf{57.99} & Fitted, 30\% & 56.15 & 55.75 & 57.28\\
LLaVA-Wild & 62.70 & Size rule, off & 60.23 & \textbf{62.90} & 60.83\\
MM-Vet & \textbf{29.00} & Global, off & 24.43 & 27.93 & 27.10\\
VizWiz & \textbf{44.40} & Global, off & 39.15 & 38.75 & 43.43\\
\bottomrule\end{tabular}
\end{minipage}\end{center}

\begin{center}\begin{minipage}{\linewidth}\centering\small
\setlength{\tabcolsep}{4pt}
\captionof{table}{\textbf{LLaVA-1.5-7B at 10\%.}}
\label{tab:main}
\label{tab:extended}
\begin{tabular}{@{}lrlrrrrr@{}}\toprule
Score & \method & Counts, filter & Uniform & COINCIDE & DataTailor & Source-sqrt & LESS$^\dagger$\\\midrule
POPE & \textbf{86.85} & Fitted, 15\% & 84.64 & 85.23 & 83.71 & 84.90 & 82.95\\
GQA & \textbf{57.90} & Global, off & 55.51 & 55.85 & 57.68 & 54.86 & 50.05\\
TextVQA & \textbf{55.08} & Size rule, off & 53.33 & 54.13 & 53.60 & 53.23 & 53.58\\
ScienceQA-image & \textbf{68.32} & Size rule, off & 66.86 & 66.40 & 67.67 & 66.90 & 67.91\\
Four-benchmark average & \textbf{66.05} & Fitted, 15\% & 65.08 & 65.40 & 65.66 & 64.97 & 63.62\\
MME-P & \textbf{1436.09} & Fitted, 5\% & 1347.93 & 1413.09 & 1429.09 & 1370.92 & 1066.34\\
MME-C & \textbf{369.29} & Fitted, 5\% & 308.09 & 293.57 & 330.83 & 314.64 & 253.69\\
SEED-image & 60.88 & Fitted, 5\% & 59.74 & 60.12 & \textbf{61.00} & 59.25 & 60.29\\
MMMU & \textbf{36.78} & Size rule, off & 34.26 & 33.93 & 33.71 & 34.41 & 34.55\\
MMBench & \textbf{59.78} & Fitted, off & 58.52 & 59.18 & 59.07 & 59.27 & 58.05\\
LLaVA-Wild & \textbf{62.60} & Fitted, 15\% & 58.32 & 61.27 & 59.57 & 59.43 & 60.37\\
MM-Vet & \textbf{28.60} & Fitted, off & 26.70 & 28.53 & 26.27 & 27.87 & 26.47\\
VizWiz & \textbf{45.90} & Size rule, off & 40.85 & 41.56 & 43.25 & 40.51 & 45.43\\
\bottomrule\end{tabular}
\end{minipage}\end{center}

\begin{center}\begin{minipage}{\linewidth}\centering\small
\setlength{\tabcolsep}{4pt}
\captionof{table}{\textbf{LLaVA-1.5-7B at 20\%.}}
\label{tab:budget-20-all}
\begin{tabular}{@{}lrlrrr@{}}\toprule
Score & \method & Counts, filter & Uniform & COINCIDE & DataTailor\\\midrule
POPE & \textbf{87.53} & Fitted, 15\% & 85.16 & 85.91 & 85.28\\
GQA & \textbf{60.07} & Global, off & 58.11 & 58.59 & 59.91\\
TextVQA & \textbf{55.83} & Size rule, 15\% & 55.00 & 55.77 & 54.87\\
ScienceQA-image & \textbf{69.41} & Fitted, 5\% & 67.20 & 67.46 & 69.39\\
Four-benchmark average & 67.35 & Fitted, 5\% & 66.37 & 66.93 & \textbf{67.36}\\
MME-P & \textbf{1467.63} & Size rule, off & 1399.55 & 1444.83 & 1435.99\\
MME-C & 314.29 & Fitted, 15\% & 309.64 & 297.50 & \textbf{321.91}\\
SEED-image & 62.16 & Fitted, off & 62.07 & 62.12 & \textbf{62.44}\\
MMMU & \textbf{35.89} & Global, off & 33.05 & 34.30 & 34.37\\
MMBench & 60.71 & Fitted, 15\% & 58.84 & \textbf{63.04} & 62.13\\
LLaVA-Wild & \textbf{62.90} & Size rule, 15\% & 59.10 & 61.00 & 60.73\\
MM-Vet & \textbf{29.20} & Fitted, 30\% & 25.35 & 28.13 & 27.63\\
VizWiz & \textbf{47.69} & Reference, 15\% & 44.32 & 44.43 & 44.43\\
\bottomrule\end{tabular}
\end{minipage}\end{center}

\section{Additional Results}
\subsection{Results across training seeds at 20\%}

\begin{center}\begin{minipage}{\linewidth}\centering\small\setlength{\tabcolsep}{3pt}
\captionof{table}{\textbf{\method across training seeds at 20\%.} Each run uses the same 132,147 examples (selection seed 1234), fitted counts, and 15\% filtering. The standard deviation of the four-benchmark average across training seeds is 0.11.}
\label{tab:twenty-replication}
\begin{tabular}{@{}lrrrrr@{}}\toprule
Training seed & POPE & GQA & TextVQA & ScienceQA-image & Mean\\\midrule
17 &87.07&59.02&54.82&68.32&67.31\\
29 &87.53&59.29&55.08&67.28&67.29\\
43 &87.06&59.51&55.14&66.73&67.11\\
\midrule
Three-seed mean &87.22&59.27&55.02&67.44&67.24\\
\bottomrule\end{tabular}

\end{minipage}\end{center}

\subsection{Component ablations at 10\%}
Each row varies the dataset counts, the filter, or the sampling rule described in \cref{app:configurations}. The column $n$ counts completed runs.
\begin{center}\begin{minipage}{\linewidth}\centering\footnotesize\setlength{\tabcolsep}{4pt}
\captionof{table}{Component ablations at 10\%. The removal fraction applies within each answer-length group.}
\begin{tabular}{@{}lllrrrrrr@{}}\toprule
Dataset counts & Removed & Clustering & $n$ & POPE & GQA & TextVQA & ScienceQA-img & Mean\\\midrule
Fitted & None & None & 3 & 84.30 & 56.37 & 52.73 & 67.34 & 65.18\\
Reference & 15\% & None & 3 & 86.13 & 54.82 & 53.42 & 66.98 & 65.34\\
Size rule & None & None & 9 & 84.47 & 55.80 & 53.32 & 67.28 & 65.22\\
Size rule & 15\% & None & 3 & 85.94 & 55.53 & 53.85 & 65.89 & 65.30\\
Fitted & None & Fine & 3 & 84.55 & 57.13 & 52.68 & 67.28 & 65.41\\
Reference & None & Fine & 3 & 85.17 & 55.79 & 53.62 & 67.38 & 65.49\\
Fitted & 15\% & Fine & 3 & 85.75 & 56.72 & 53.37 & 65.81 & 65.41\\
Fitted & 5\% & None & 3 & 84.50 & 56.62 & 53.41 & 66.60 & 65.28\\
Fitted & 30\% & None & 3 & 85.63 & 54.21 & 53.03 & 65.84 & 64.68\\
\bottomrule\end{tabular}
\end{minipage}\end{center}
\subsection{Matched 7B controls at 10\%}
The doubled-GQA control and the fitted counts both use 14,430 GQA examples and divide the remaining budget differently. Both use the same candidate pool and 15\% filtering, with matching selection and training seeds. The four-benchmark averages are 65.60\% and 65.54\%, respectively.

\begin{center}\begin{minipage}{\linewidth}\centering\small
\setlength{\tabcolsep}{4pt}
\captionof{table}{\textbf{Doubled-GQA comparison at 10\%.} All rows use selection seed 1234.}
\begin{tabular}{@{}lrrrrrr@{}}\toprule
Configuration & Training seed & POPE & GQA & TextVQA & ScienceQA-image & Mean\\\midrule
Doubled GQA with filtering & 17 & 86.07 & 56.08 & 53.75 & 66.58 & 65.62\\
Doubled GQA with filtering & 29 & 85.97 & 56.46 & 54.05 & 65.59 & 65.52\\
Doubled GQA with filtering & 43 & 86.17 & 57.22 & 54.06 & 65.15 & 65.65\\
\bottomrule\end{tabular}
\end{minipage}\end{center}

\subsection{Components at each budget}
\begin{center}\begin{minipage}{\linewidth}\centering\small\setlength{\tabcolsep}{4pt}
\captionof{table}{Four-benchmark averages by budget and setting. SD gives the standard deviation across training runs where available.}
\begin{tabular}{@{}llrr@{}}\toprule
Budget & Configuration & Mean & SD\\\midrule
5\% & Uniform & 63.73 & 0.39\\
5\% & Fitted counts without filtering & 63.93 & 0.19\\
5\% & Reference counts with filtering & 63.60 & 0.10\\
5\% & \method & 64.28 & 0.05\\
5\% & Size-rule counts with filtering & 64.32 & 0.22\\
10\% & Uniform & 65.00 & 0.21\\
10\% & Fitted counts without filtering & 65.18 & 0.26\\
10\% & Reference counts with filtering & 65.34 & 0.21\\
10\% & \method & 65.54 & 0.04\\
10\% & Size-rule counts with filtering & 65.30 & 0.20\\
20\% & Uniform & 66.37 & 0.20\\
20\% & Fitted counts without filtering & 67.01 & \\
20\% & Reference counts with filtering & 66.69 & \\
20\% & \method & 67.24 & 0.11\\
\bottomrule\end{tabular}
\end{minipage}\end{center}

\begin{center}\begin{minipage}{\linewidth}\centering\small\setlength{\tabcolsep}{4pt}
\captionof{table}{Additional benchmark scores for three component settings at 5\%.}
\begin{tabular}{@{}lrrrrrrrr@{}}\toprule
5\% configuration & MME-P & MME-C & SEED-image & MMMU & MMBench & LLaVA-Wild & MM-Vet & VizWiz\\\midrule
Fitted counts without filtering & 1311.85 & 305.00 & 56.35 & 34.00 & 56.38 & 62.00 & 23.60 & 35.39\\
Reference counts with filtering & 1249.79 & 332.14 & 58.13 & 34.44 & 55.61 & 60.00 & 27.80 & 38.05\\
\method & 1304.19 & 276.79 & 58.58 & 34.89 & 57.91 & 59.80 & 25.20 & 37.21\\
\bottomrule\end{tabular}
\end{minipage}\end{center}

\subsection{Additional 7B results at 20\%}
With fitted counts and clustering, adding the filter improves VizWiz and MMMU but lowers MME perception.

\begin{center}\begin{minipage}{\linewidth}\centering\small
\setlength{\tabcolsep}{4pt}
\captionof{table}{\textbf{7B component settings and controls at 20\%.} The removal fraction is 15\% wherever a filter is used.}
\label{tab:7b20-control-core}
\begin{tabular}{@{}llrrrrr@{}}\toprule
Setting & Row & POPE & GQA & TextVQA & ScienceQA-image & Mean\\\midrule
Fitted counts + clustering & 1 & 84.92 & 60.26 & 55.04 & 67.43 & 66.91\\
Fitted counts + clustering + filter & 2 & 86.86 & 59.24 & 55.03 & 67.53 & 67.16\\
Reference counts + clustering & 3 & 84.26 & 58.17 & 55.56 & 66.14 & 66.03\\
Fitted counts + random draw from scored candidates & 4 & 85.50 & 59.66 & 54.94 & 66.93 & 66.76\\
Doubled GQA + filter & 5 & 87.26 & 59.46 & 54.63 & 67.33 & 67.17\\
Reference counts + clustering + filter & 6 & 86.91 & 58.00 & 54.96 & 68.07 & 66.99\\
\bottomrule\end{tabular}
\end{minipage}\end{center}
\begin{center}\begin{minipage}{\linewidth}\centering\small
\setlength{\tabcolsep}{4pt}
\captionof{table}{\textbf{Other benchmarks for the same 7B 20\% runs.} Row numbers match Table~\ref{tab:7b20-control-core}. MME-P and MME-C are in points. Other scores are percentages.}
\label{tab:7b20-control-extended}
\begin{tabular}{@{}lrrrrrrrr@{}}\toprule
Row & MME-P & MME-C & SEED-image & MMMU & MMBench & VizWiz & LLaVA-Wild & MM-Vet\\\midrule
1 & 1472.21 & 274.64 & 62.01 & 34.33 & 59.95 & 41.54 & 60.60 & 27.40\\
2 & 1417.59 & 286.07 & 60.96 & 35.11 & 59.86 & 45.98 & 55.70 & 29.90\\
3 & 1450.98 & 284.64 & 60.68 & 35.00 & 60.37 & 42.31 & 57.70 & 26.60\\
4 & 1416.01 & 286.43 & 62.37 & 32.56 & 61.56 & 45.05 & 60.00 & 27.00\\
5 & 1414.79 & 255.00 & 60.28 & 31.44 & 59.78 & 44.21 & 60.10 & 28.60\\
6 & 1349.83 & 266.79 & 60.86 & 31.89 & 59.10 & 45.04 & 61.20 & 25.80\\
\bottomrule\end{tabular}
\end{minipage}\end{center}

\subsection{7B ablations across training seeds at 5\%}
With fitted counts, the four-benchmark average across three training seeds is 64.29\% for clustering with 15\% filtering and 63.50\% for 30\% filtering.

\begin{center}\begin{minipage}{\linewidth}\centering\small
\setlength{\tabcolsep}{4pt}
\captionof{table}{\textbf{7B ablations at 5\%.} The table lists training seeds for selection seed 1234.}
\label{tab:7b5-seed-controls}
\begin{tabular}{@{}lrrrrrr@{}}\toprule
Setting & Seed & POPE & GQA & TextVQA & ScienceQA-img & Mean\\\midrule
Fitted + clustering + 15\% filter & 17 & 85.71 & 53.74 & 51.82 & 65.99 & 64.31\\
 & 29 & 85.61 & 53.69 & 51.82 & 65.89 & 64.25\\
 & 43 & 85.79 & 53.67 & 52.17 & 65.54 & 64.29\\
Fitted + 30\% filter & 17 & 85.24 & 51.70 & 51.97 & 65.89 & 63.70\\
 & 29 & 84.99 & 51.80 & 51.77 & 64.65 & 63.30\\
 & 43 & 85.21 & 51.84 & 51.37 & 65.59 & 63.50\\
Reference + clustering + 15\% filter & 17 & 84.79 & 52.52 & 52.39 & 65.69 & 63.85\\
\bottomrule\end{tabular}
\end{minipage}\end{center}

\section{Selection Cost}
The 42 pilots used to fit the loss curve took 40.99 L40S GPU-hours, including setup and restarts. This total includes the 39 pilots used to compare prediction errors. The pilot for visual scoring trained separately on 4,096 examples and took 0.95 GPU-hours.

Scoring the 186,105 candidates at 10\% took 31.60 GPU-hours. We ran both the scoring model and the starting model on the real and gray images, for 744,420 forward passes. The filter uses the scoring model's 372,210 passes. The timing includes both models. These measured steps add up to 73.54 GPU-hours. The subtotal covers the pilots and scoring. Curve fitting, training on the selected sets, and evaluation are separate.

\section{Matched Component Comparisons}
With fitted counts, filtering raises the four-benchmark average by 0.25 on a scale from 0 to 100 compared with drawing at random from the same scored candidates. Two of the three paired runs improve. The interval includes zero.

\begin{center}\begin{minipage}{\linewidth}\centering\small\setlength{\tabcolsep}{5pt}
\captionof{table}{\textbf{Matched comparisons at 10\%.} The scores average four benchmarks. Differences subtract the listed row from fitted counts with 15\% filtering. The exception ($^{*}$) compares the fitted and size-rule counts with both filters off. $^{\dagger}$ has an unadjusted 95\% interval of $[-0.84,1.35]$ across training seeds. All rows use selection seed 1234.}
\label{tab:modification-evidence}
\begin{tabular}{@{}lrrr@{}}\toprule
Matched configuration or contrast & Mean & Difference & Completed pairs\\\midrule
Fitted counts + 15\% filter &65.54&\textemdash&3\\
Fitted counts without filtering &65.18&$+0.36$&3\\
Reference counts + 15\% filter &65.34&$+0.21$&3\\
Size-rule counts + 15\% filter &65.30&$+0.24$&3\\
Size-rule counts without filtering &65.26&$-0.08^{*}$&3\\
Random draw from scored candidates &65.29&$+0.25^{\dagger}$&3\\
\bottomrule\end{tabular}

\end{minipage}\end{center}

With the same filter, fitted counts improve POPE, GQA, and ScienceQA-image over the size rule, while TextVQA falls. With the fitted counts held fixed, adding the filter improves POPE and TextVQA and lowers GQA and ScienceQA-image.

\end{document}